\documentclass[conference]{IEEEtran}
\IEEEoverridecommandlockouts
\usepackage{times}

\usepackage[numbers,sort]{natbib}
\usepackage{multicol}
\usepackage{amsmath,amssymb}
\usepackage{graphicx}
\usepackage{booktabs}
\usepackage{comment}
\usepackage{xcolor} 
\usepackage[bookmarks=true]{hyperref}

\usepackage{algorithm}
\usepackage[noend]{algpseudocode}
\makeatletter
\newcommand{\algmargin}{\the\ALG@thistlm}
\makeatother
\algnewcommand{\parState}[1]{\State\parbox[t]{\dimexpr\linewidth-\algmargin}{\strut #1\strut}}
\graphicspath{{figs/}}
\newcommand{\todo}[1]{{\color{red}[TODO: #1]}}

\begin{document}

\title{DashFORL: Stabilizing and Accelerating Contact-Rich First-Order Reinforcement Learning}

\author{%
\IEEEauthorblockN{Derek Fan$^{1*}$, Ben Gu$^{2*}$, Thomas Chun Fai Lee$^{2}$, David Ologan$^{1}$, and Aaron M. Johnson$^{1,2}$%
\thanks{$^{*}$Equal contribution.}%
\thanks{Contact: \texttt{bengu@cs.cmu.edu}, \texttt{amj1@andrew.cmu.edu}.}%
\thanks{This work was supported in part by the Assistant Secretary of the Army for Acquisition, Logistics, and Technology (ASA) ALT FUZE Contracting Office under Contract No.\ W51701-26-C-A154, in collaboration with FieldAI. This work used Bridges-2 at Pittsburgh Supercomputing Center through allocation CIS240861 from the Advanced Cyberinfrastructure Coordination Ecosystem: Services \& Support (ACCESS) program, which is supported by U.S. National Science Foundation grants \#2138259, \#2138286, \#2138307, \#2137603, and \#2138296.}}
\IEEEauthorblockA{$^{1}$Department of Mechanical Engineering, $^{2}$Robotics Institute\\
Carnegie Mellon University, Pittsburgh, PA, USA}}

\maketitle

\IEEEpeerreviewmaketitle

\begin{abstract}
Zeroth-order reinforcement learning (ZORL) algorithms such as Proximal Policy Optimization (PPO) treat simulators as black boxes. First-order reinforcement learning (FORL) methods instead backpropagate through differentiable simulators to obtain low-variance analytic policy gradients. However, FORL has historically struggled with stability, scalability, and training speed, especially on contact-rich tasks. We first analyze common pitfalls in differentiating through collision detection and contact solvers. Next, to address these issues, we propose DashFORL, a training framework spanning simulator, learning algorithm, and network architecture improvements. Its accompanying algorithm, BatchSHAC, extends Short-Horizon Actor-Critic (SHAC) with truncated batching, to improve its state coverage, and includes modern reinforcement learning architectures and training practices that stabilize its networks. Finally, DashFORL is ablated and benchmarked on standard locomotion and manipulation tasks in MuJoCo Playground, demonstrating a severalfold reduction in training time relative to previous ZORL and FORL algorithms.

\end{abstract}


\section{Introduction}
\label{sec:intro}

Improving how much a robot policy learns from each simulated interaction can reduce training time and make large-scale policy learning more practical. Traditional zeroth-order reinforcement learning (ZORL) algorithms such as Proximal Policy Optimization (PPO)~\cite{schulman2017proximal} treat massively parallel GPU simulators as black boxes, estimating policy gradients from large batches of sampled returns~\cite{rudin2022learning,ZakkaK-RSS-25}. In contrast, first-order RL (FORL) computes analytic policy gradients by differentiating the return through the simulator with backpropagation through time (BPTT); FORL can provide a more direct, lower-variance learning signal by showing how policy changes affect the return through future simulated dynamics, reducing the number of interactions needed to learn.

Although its analytic policy gradients can have lower variance in smooth regimes~\cite{suh2022differentiable}, and methods such as Short-Horizon Actor-Critic (SHAC)~\cite{xu2022accelerate} need far fewer environment steps, FORL often requires longer wall-clock training~\cite{xu2022accelerate,opat2026opendiffloco}: every update requires a backward pass through the simulator, and contact makes its gradients unstable. To speed up wall-clock time, recent methods rely on a specialized differentiable engine~\cite{lu2026nablamimic} or a learned world model~\cite{supermimic2026}. However, it remains unclear which principles account for their success in speed and whether these transfer to other contact-rich tasks.

The stability and speed of FORL depend jointly on the simulator, the learning algorithm, and the network architecture. We examine all three here using MJX~\cite{mujocodocs} in locomotion and manipulation tasks from MuJoCo Playground~\cite{ZakkaK-RSS-25}.

\begin{figure}[t]
  \centering
  \includegraphics[width=.95\columnwidth]{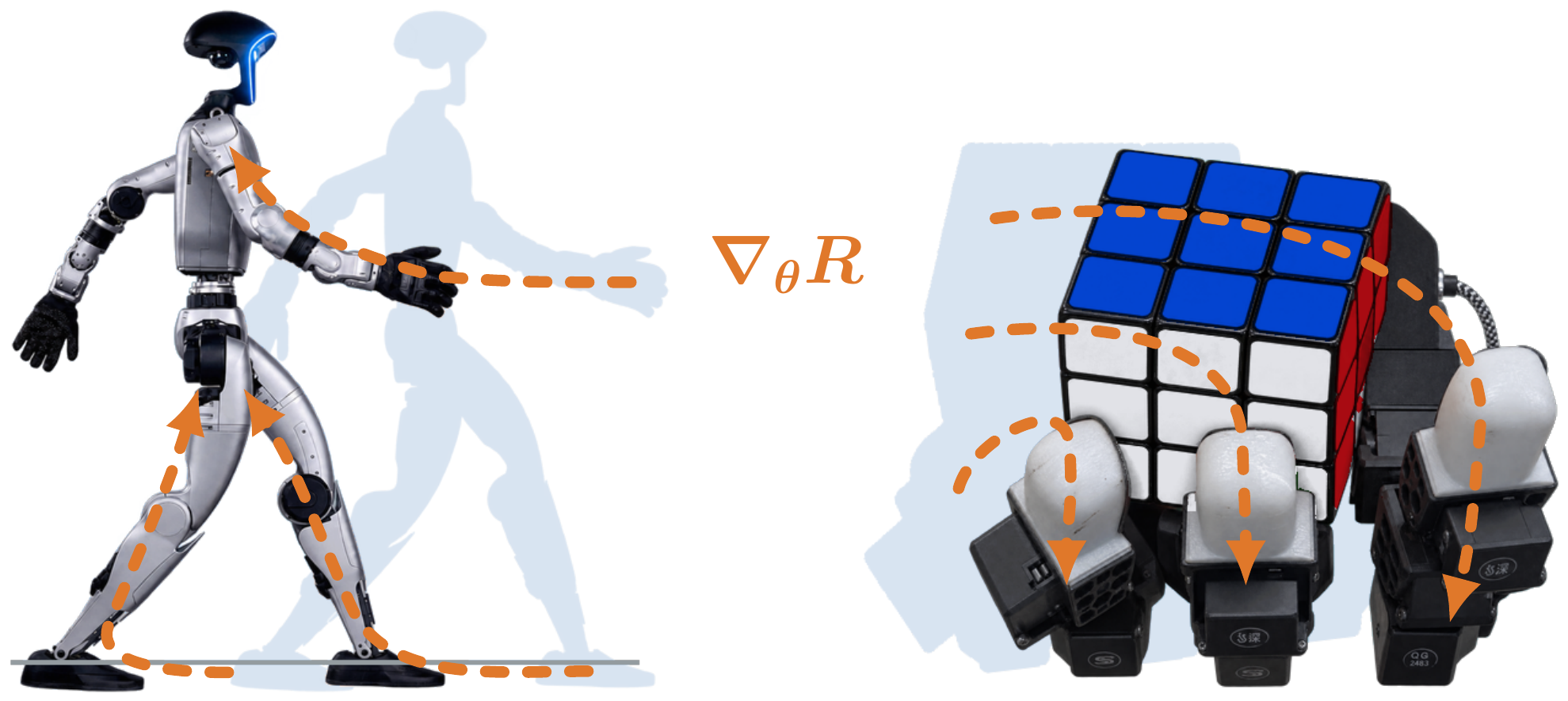}%
  \caption{Analytic policy gradients through contact. Dynamics gradients (dashed) flow from the reference poses (blue) through the contacts with the ground and the cube, and up each robot's limbs into its proprioception, giving the policy gradient $\nabla_\theta R$.}
  \label{fig:teaser}
\end{figure}

\begin{figure*}[t]
  \centering
  \includegraphics[width=.97\textwidth]{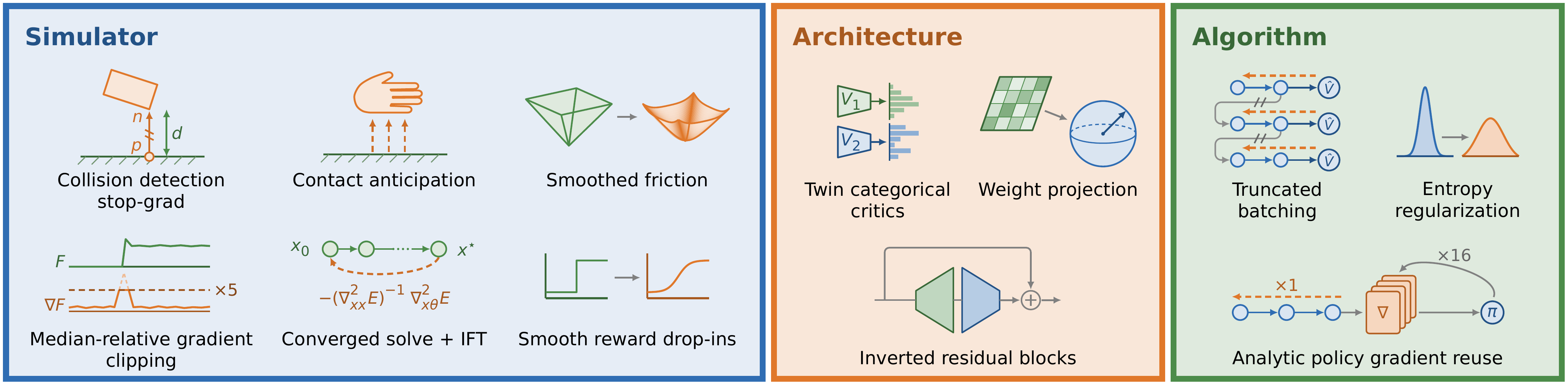}%
  \caption{Overview of DashFORL.
  \emph{Simulator} (blue): stop-gradient through collision detection, contact anticipation, smoothed friction, median-relative gradient clipping, converged solves with implicit differentiation (IFT), and smooth reward drop-ins.
  \emph{Architecture} (orange): twin categorical critics, weight projection, and inverted residual blocks.
  \emph{Algorithm} BatchSHAC (green): truncated batching, entropy regularization, and analytic policy gradient reuse.}
  \label{fig:overview}
\end{figure*}

For FORL to learn reliably, simulator gradients must give a stable signal about how actions affect future returns, Fig.~\ref{fig:teaser}. Contact often disrupts this signal: collision derivatives amplify gradients for certain geometries~\cite{lu2026nablamimic} while unconverged contact solves make gradients inaccurate~\cite{shu2026samephysics}. These effects destabilize policy updates and undermine the benefits of analytic gradients. Selective stop-gradients mitigate the former, while solving to convergence and differentiating via the Implicit Function Theorem (IFT) addresses the latter without the cost of unrolling. Here, we use MJX rather than the speed-optimized MuJoCo Warp~\cite{mjwarp2025} because the latter does not support comparisons between unrolling and IFT. Furthermore, contact transition smoothing methods have been proposed to efficiently facilitate contact mode exploration from first-order gradients \cite{Paulusetal26diffmjx, kim2026diffcontactdifferentiablecontactdynamics}.

The algorithm of choice must also manage how far gradients propagate. SHAC backpropagates through a finite rollout window and uses a critic beyond it, trading state coverage against gradient stability~\cite{xu2022accelerate}. To overcome this tradeoff, we propose a novel FORL algorithm, BatchSHAC, utilizing truncated batching to split each rollout into several shorter parallel BPTT windows, each bootstrapped by the critic. Additionally, we stabilize and accelerate training using twin distributional critics~\cite{bellemare2017distributional}, inverted residual blocks~\cite{KimD-RSS-26}, weight projection~\cite{lee2025hyperspherical}, entropy regularization~\cite{xing2024stabilizing}, and PPO-style reuse of each simulator gradient~\cite{pmlr-v306-zhong26r}.

Together, these components constitute a single training framework: \textbf{D}ifferentiable \textbf{a}nd \textbf{s}table contact gradients in \textbf{h}igh-throughput \textbf{F}irst-\textbf{O}rder \textbf{R}einforcement \textbf{L}earning (DashFORL), summarized in Fig.~\ref{fig:overview}.
The first hypothesis is that DashFORL reaches a fixed target return in less wall-clock time and fewer environment steps than PPO. The second hypothesis is that DashFORL achieves its highest fixed target return when all of the following components are included:
\begin{enumerate}
\item \emph{Simulator:} stopping gradients through the collision point and frame, running the contact solver to convergence, implicitly differentiating the solver, smoothing contact mode transitions, and clipping simulator gradients relative to their batch-median;
\item \emph{Algorithm:} truncated batching, entropy regularization, and action-gradient reuse; and
\item \emph{Architecture:} twin categorical critics, network weight projection onto a fixed-norm sphere, and inverted residual block networks.
\end{enumerate}
Our contributions include the gradient analysis (Sec.~\ref{sec:analysis}); BatchSHAC algorithm and DashFORL framework (Sec.~\ref{sec:method}); and an evaluation against FORL and ZORL baselines (Sec.~\ref{sec:ppo}). We will make the code publicly available upon acceptance.

\section{Collision and Contact Gradient Analysis}
\label{sec:analysis}

Modern simulators typically model contact interactions in two stages: collision detection identifies contacts and their geometry, and a contact solver computes constraint forces. Backpropagating through each stage can introduce distortions into the cumulative policy gradient. In the context of FORL, we examine potential pitfalls and improvements in differentiating through contact interactions that have previously been studied in isolation.

\subsection{Collision Detection Gradient Magnification}
\label{sec:collision-stopgrad}

\begin{figure}[t]
  \centering
  \includegraphics[width=.98\columnwidth]{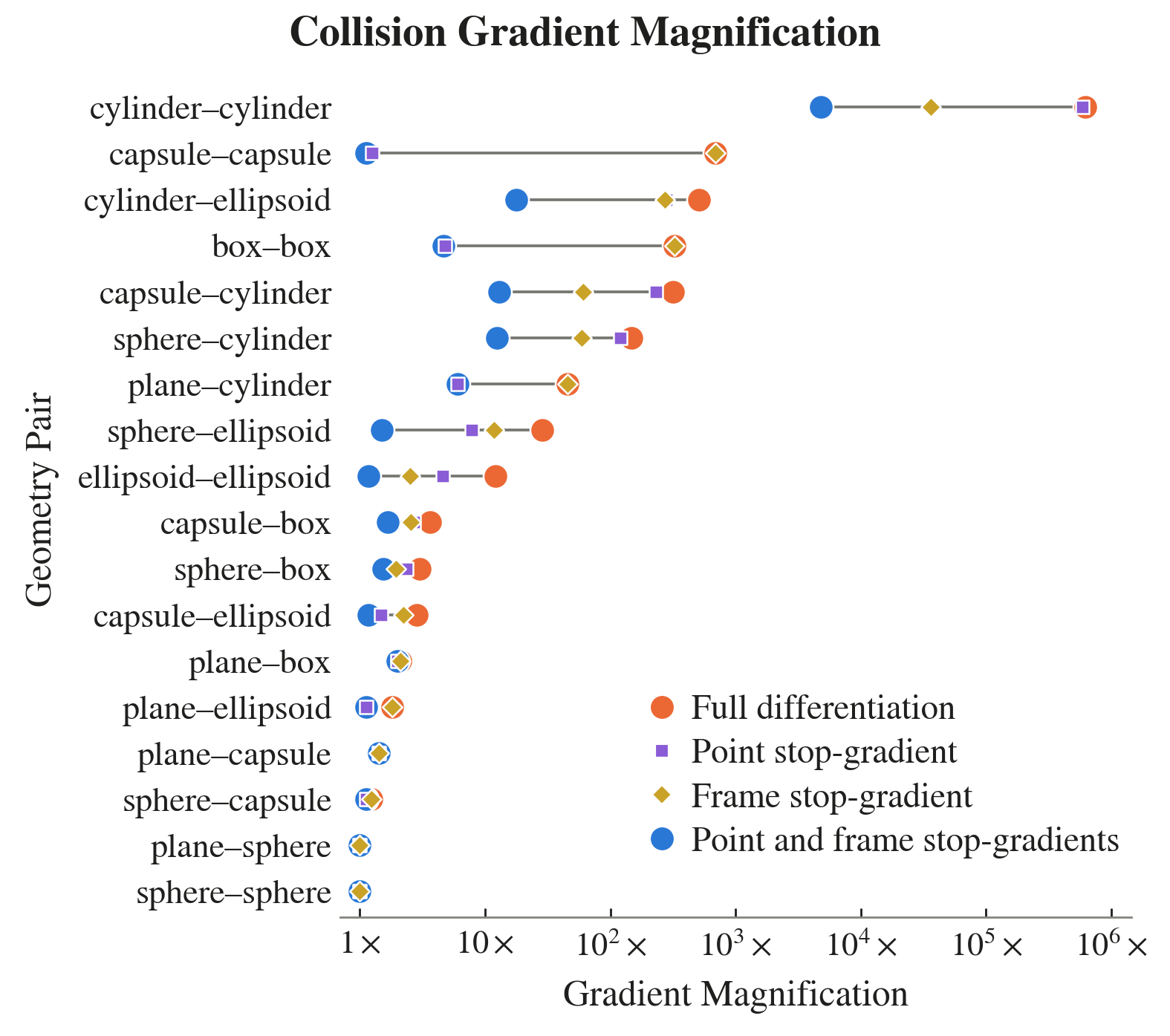}%
  \vspace{-.5em}
\caption{Stopping both the contact-point and frame gradients gives the
lowest or tied-lowest magnification for every geometry pair. Each marker
shows the 99.9th percentile of collision-call magnification for one pair
and differentiation setting. The x-axis uses a base-10 logarithmic scale.}
  \label{fig:collision-stopgrad}
  \vspace{-10pt}
\end{figure}

\begin{figure}[t]
  \centering
  \includegraphics[width=\columnwidth]{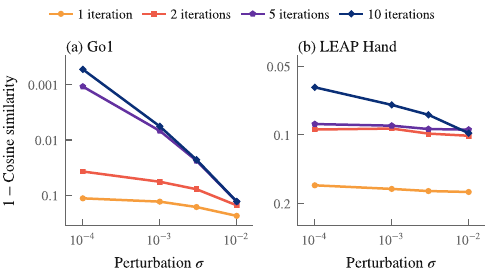}%
  \caption{Gradient disagreement under small action perturbations $\sigma$.
  One minus the mean cosine similarity between the gradient at the PPO policy's actions and at the same actions plus $\sigma$ (1024 states, $T=16$, unrolled backward pass).
  Raising the iteration cap stabilizes  the gradient direction on both robots. Playground runs one iteration on Go1 and five on the LEAP Hand.}
  \label{fig:solconv}
  \vspace{-10pt}
\end{figure}

Prior work reports collision-gradient artifacts in specific contact configurations~\cite{lu2026nablamimic,Paulusetal26diffmjx}, but gradient magnification across different types of collision pairs has not been systematically compared. We address this gap by measuring gradient amplification for 18 geometric pairings, including cylinder, ellipsoid, capsule, sphere, box, and plane, under a common protocol (Fig.~\ref{fig:collision-stopgrad}). We identify pairs that distort policy gradients during contact-rich learning.

Each scene isolates one pair with one fixed and one free geometry. The 1\,m geometries start 2\,m apart, and the free body is pulled from rest toward the fixed one. For each pair, we run 1,024 rollouts with random starting orientations and approach directions. About half start near alignment, where contact points are least well defined and contact gradients are largest. All four differentiation settings use the same collision calls. Magnification is the outgoing gradient norm divided by the incoming norm. We count only overlapping calls and rank overflows highest. We summarize the magnifications with the 99.9th percentile, meaning about 999 in 1,000 calls have magnification at or below the reported value.

With full differentiation, nine of the 18 pairs exceed $10\times$ magnification at the 99.9th percentile. Stopping gradients through both the contact frame and point reduces this count to four and gives the lowest or tied-lowest magnification for every pair at all three percentiles. Cylinder--cylinder contacts show the largest residual magnification; parallel cylinders can touch along their sides, leaving the contact point nonunique~\cite{honein2024dynamics}. For this pair,
stopping the frame gradient alone lowers the 99.9th percentile from $620{,}000\times$ to $36{,}300\times$. Additionally, stopping the point gradient lowers it to $4{,}810\times$.

\subsection{Contact Solver Gradient Sensitivity}
\label{sec:solconv}

RL benchmarks often cap contact solves at one or a few iterations, which can bias their derivatives~\cite{blondel2022efficient,shu2026samephysics}. On two simulated robot tasks, we test how the contact solver's iteration cap affects gradient agreement between nearby action sequences. For states visited by a PPO-trained policy, we backpropagate the return through $T=16$ open-loop actions and compare the resulting action gradient with the gradient after adding Gaussian noise of variance $\sigma^2$ to the actions. Disagreement is one minus the cosine similarity between the two gradients.

For a smooth solver gradient, disagreement scales with $\sigma^2$ while for non-smooth gradients, it should remain relatively unchanged. In both of our tests, we find that ten solver iterations yield less disagreement than one at every tested $\sigma$ (Fig.~\ref{fig:solconv}). In the Go1 velocity tracking task, reducing $\sigma$ from $10^{-2}$ to $10^{-4}$ lowers disagreement from 0.23 to 0.11 for a one-iteration solve, but from 0.13 to $5\times10^{-4}$ with ten iterations, approaching the $10^{-5}$ expected for a smooth solver gradient. In the LEAP Hand task, disagreement falls only from 0.10 to 0.06 with ten iterations, indicating that contact itself, rather than the iteration cap, causes the remaining non-smoothness.

\subsection{Backward-Pass Computational Cost Analysis}
\label{sec:2x2}
\begin{figure}[t]
  \centering
  \includegraphics[width=\columnwidth]{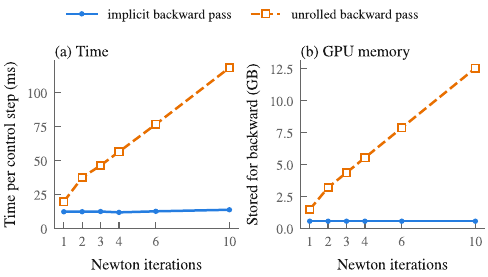}%
  \caption{The implicit backward pass keeps the backward cost flat in the iteration cap; the unrolled one grows linearly. Go1, one control step for 1024 environments: (a)~time the backward pass adds to the forward step, (b)~GPU memory stored for it; lower is cheaper.
  One RTX~5080, median of ten calls.}
  \label{fig:2x2-train}
\end{figure}

Because raising the solver iteration cap can reduce gradient sensitivity to small action changes while making backpropagation more expensive (Sec.~\ref{sec:solconv}), we compare IFT against unrolling. Rather than unrolling each iteration, using IFT differentiates the stationarity conditions at the returned solution~\cite{layeghi2026amortisingtrajectoryoptimisationresidual,lu2026nablamimic,kucera2026ostrich}, so the cost of the backward pass is decoupled from the iteration count. We find that the time and memory cost of IFT is lower than unrolling at every iteration cap: for one Go1 control step in 1024 environments (Fig.~\ref{fig:2x2-train}), IFT adds 12--14\,ms and stores 0.58\,GB regardless of the cap, whereas unrolling already costs 20\,ms and 1.5\,GB at a single iteration and grows to 118\,ms and 12.6\,GB at ten.

\section{DashFORL Framework}
\label{sec:method}

Informed by the gradient stability, sensitivity, and computational analyses in (Sec.~\ref{sec:analysis}), we organize our training framework into simulator, algorithmic, and architectural categories. These are summarized in
Fig.~\ref{fig:overview} and Algorithm~\ref{alg:recipe}.

\subsection{Simulation-Side Components}

\subsubsection{Stable Collision Detection Gradients}\label{dash:coll}
DashFORL stops gradients through the contact point and frame, whose derivatives can amplify gradients (Sec.~\ref{sec:collision-stopgrad}), while preserving the signed-distance derivative. Like $\nabla$Mimic's heuristic collision-gradient treatment~\cite{lu2026nablamimic} and SuperMimic's learned world-model surrogates~\cite{supermimic2026}, this aims to prevent collision handling from destabilizing FORL updates.

\subsubsection{Fast, Consistent Contact Solver Gradients}\label{dash:solver}
FORL needs contact gradients that are consistent and inexpensive to compute.
A premature solve degrades the former (Sec.~\ref{sec:collision-stopgrad}) while unrolling undermines the latter (Sec.~\ref{sec:2x2}). In DashFORL, we raise the solver iteration cap to ten and implicitly differentiate the solve, addressing both issues.
$\nabla$Mimic also differentiates implicitly through a specialized simulator backend~\cite{lu2026nablamimic}, whereas SuperMimic sidesteps solver gradients by backpropagating through a learned world model~\cite{supermimic2026}. The commonality between all of these methods is that solver gradients should stay well-behaved and computationally cheap.

\subsubsection{Constraint Cost Smoothing} \label{dash:smoothing}
Contact gradients jump whenever the policy explores a new sequence of contact modes, such as lift-off or stick/slip transitions.
Smoothing these transitions in the backward pass, while leaving the forward simulation untouched, gives more consistent search directions and better exploration of contact modes.

MuJoCo treats contact forces as soft constraints and resolves all constraint forces by solving s convex optimization: it finds the accelerations $\dot v$ that minimize
\begin{equation}
E(\dot v) = \tfrac12 \lVert \dot v - \dot v_{\mathrm{free}} \rVert_M^2 + C(r), \qquad r = J\dot v - a_{\mathrm{ref}},
\label{eq:mj-solve}
\end{equation}
where $\dot v_{\mathrm{free}}$ is the unconstrained acceleration, $M$ the mass matrix, $J$ the constraint Jacobian, and $C$ a penalty on the constraint residuals $r$~\cite{mujocodocs}.
Each contact or joint-limit row adds $D_i\,\tfrac12\max(0,-r_i)^2$ to $C$, with stiffness $D_i$, which is nonzero only when that constraint is violated.
Every row is thus an on/off switch, and the gradient jumps whenever one flips.

In the backward pass of DashFORL's simulator, we read each $\max(0,x)$ as a ReLU and replace it with a smoothed surrogate $\phi$.
Because rows differ in units and scale, we apply $\phi$ in normalized coordinates: each residual is divided by a row-specific width $\tau_i$, a fixed fraction $\beta$ of the row's typical residual, smoothed, and scaled back.
Since the cost $\tfrac12\max(0,x)^2$ is the antiderivative of the ReLU, its smoothed version is the antiderivative $F$ of $\phi$, so each row's cost becomes
\begin{equation}
D_i\,\tfrac12\max(0,-r_i)^2 \;\longrightarrow\; D_i\,\tau_i^2\,F(-r_i/\tau_i).
\label{eq:smooth-cost}
\end{equation}
The smoothed cost stays convex, so the backward pass remains well-posed. Like with DiffContact~\cite{kim2026diffcontactdifferentiablecontactdynamics}, a good differentiable simulator should smooth out sharp contact transitions in its backward pass to facilitate efficient search over nearby contact modes.

\subsubsection{Contact Anticipation}
A contact contributes no gradient until it is active, so the policy cannot learn from contacts it has not yet made.
Following DiffMJX~\cite{Paulusetal26diffmjx}, the backward pass of DashFORL's simulator contains small contact forces between nearby geometries while leaving the forward simulation unchanged. These long-range contact gradients let an action be credited for the contact it is about to cause. This can be interpreted as a smoothing of the touchdown gradient, which accounts for the only contact transition that is not captured by the constraint smoothing (Sec.~\ref{dash:smoothing}) and further improves search over contact modes.

\subsubsection{Median-Relative Gradient Clipping}
Stiff, rare contact events can dominate simulator gradients and suppress all other search directions. Following $\nabla$Mimic~\cite{lu2026nablamimic}, each action gradient through the simulator in DashFORL is clipped to at most $\kappa$ times the batch median (Alg.~\ref{alg:recipe}, line~8). Similar to the takeaways of (Sec.~\ref{dash:coll}) and (Sec.~\ref{dash:solver}), this intervention keeps gradients well-behaved and informative.

\subsubsection{Smooth Reward Drop-ins}
Although MJP provides standard RL tasks and benchmarks, its rewards are specialized for PPO and utilize non-smooth operations whose gradients vanish or jump. DashFORL modifies all non-smooth reward terms with SoftJAX's straight-through drop-ins~\cite{pmlr-v306-paulus26a}, making every MJP task differentiable while not biasing the meaning of each reward's forward evaluation.

\subsection{Algorithmic Components}
We present BatchSHAC, a FORL algorithm with the following features.

\begin{algorithm}[t]
  \caption{One BatchSHAC training iteration. A rollout of $T$ control steps is cut into $K$ windows that are differentiated as one batch, so the update covers all $T$ steps while every gradient passes through only $T/K$.}
  \label{alg:recipe}
  \small
  \newcommand{\algpart}[1]{\Statex \hspace*{-\dimexpr\labelwidth+\labelsep\relax}\textbf{#1}}
  \begin{algorithmic}[1]
    \algpart{Input:} actor $\pi_\theta$; twin critics $V_{\phi_1}, V_{\phi_2}$ with mean $\bar V$; differentiable simulator $f$ with reward $r_t$ and observation $o_t$ of state $s_t$; initial states $s_0$ of $N$ environments.
    \algpart{Parameters:} rollout length $T$; windows $K$ with starts \mbox{$t_k = (k-1)T/K$} and \mbox{$t_{K+1} = T$}; discount $\gamma$; trace decay $\lambda$; entropy coefficient $\alpha$ and target entropy $\bar{\mathcal{H}}$; clipping factor $\kappa$; epochs $E$; importance-ratio range \mbox{$[w_{\min}, w_{\max}]$}; KL weight $\beta$.
    \algpart{Rollout}
    \For{$t = 0, \dots, T-1$}
      \State \textbf{if} $t \in \{t_1, \dots, t_K\}$ \textbf{then} $s_t \gets \mathrm{sg}(s_t)$ \Comment{stop-gradient}
      \State $a_t \sim \pi_\theta(\cdot \mid o_t)$;\ \ $s_{t+1} \gets f(s_t, a_t)$
      \State $\tilde r_t \gets r_t - \alpha\bigl(\log \pi_\theta(a_t \mid o_t) + \bar{\mathcal{H}}\bigr)$
    \EndFor
    \State $\pi_{\mathrm{old}} \gets \pi_\theta$ \Comment{policy that collected the rollout}
    \algpart{Analytic gradient} (one backward pass over all $KN$ windows)
    \State $J \gets \sum_{n=1}^{N} \sum_{k=1}^{K} \Bigl(\sum_{t=t_k}^{t_{k+1}-1} \gamma^{t}\, \tilde r_t + \gamma^{t_{k+1}}\, \bar V(s_{t_{k+1}})\Bigr)$
    \State $g_t \gets \partial J / \partial a_t$ \Comment{backpropagated through $f$}
    \State $g_t \gets \mathrm{clip}\bigl(g_t,\ \kappa \cdot \mathrm{median}_n \lVert g_t \rVert\bigr)$
    \algpart{Policy update} ($E$ epochs reusing $g_t$)
    \For{$e = 1, \dots, E$}
      \State $\tilde a_t \gets a_t$ regenerated by $\pi_\theta$ with the rollout noise
      \State $w_t \gets \pi_\theta(a_t \mid o_t)\, /\, \pi_{\mathrm{old}}(a_t \mid o_t)$
      \State $w_t \gets 0$ \textbf{if} $w_t \notin [w_{\min}, w_{\max}]$
      \State $L \gets -\sum_t w_t \bigl(g_t^{\top} \tilde a_t - \alpha \log \pi_\theta(a_t \mid o_t)\bigr)$
      \Statex \hspace{\algorithmicindent}\hspace{2.2em}${}+ \beta\, \mathrm{KL}(\pi_{\mathrm{old}} \,\|\, \pi_\theta)$
      \State $\theta \gets \mathrm{Project}\bigl(\mathrm{Adam}(\theta, \nabla_\theta L)\bigr)$ \Comment{weight projection}
    \EndFor
    \State $L_\alpha \gets -\log\alpha\, \sum_t \bigl(\log \pi_\theta(a_t \mid o_t) + \bar{\mathcal{H}}\bigr)$
    \State $\log\alpha \gets \mathrm{Adam}(\log\alpha, \nabla_{\log\alpha} L_\alpha)$
    \algpart{Critic update}
    \State $y_t \gets$ categorical TD($\lambda$) target from $\min(V_{\phi_1}, V_{\phi_2})$
    \State $L_i \gets \sum_t \mathrm{CE}\bigl(y_t, V_{\phi_i}(s_t)\bigr)$ for $i = 1, 2$
    \State $\phi_i \gets \mathrm{Adam}(\phi_i, \nabla_{\phi_i} L_i)$ for $i = 1, 2$
  \end{algorithmic}
\end{algorithm}
\subsubsection{Entropy Regularization}
Standard policy gradients can prematurely shrink action noise, curbing exploration and leaving rollouts heavily seed-dependent. Following SAPO~\cite{xing2024stabilizing}, we include maximum-entropy bonus with automatic temperature tuning in BatchSHAC~\cite{xu2022accelerate}, which improves policy exploration and reduces seed-to-seed variance.

\subsubsection{Analytic Action Gradient Reuse}
Since the wall-clock time of FORL training is dominated by the backward pass through the simulator, BatchSHAC reuses each analytic action gradient $g_t=\partial J/\partial a_t$ for several policy steps.
Following RPO~\cite{pmlr-v306-zhong26r}, each of the policy epochs reweights $g_t$ by the importance ratio to the collecting policy, zeros it outside a range, and adds a KL divergence penalty to the surrogate policy loss (Alg.~\ref{alg:recipe}). This is similar to $\nabla$Mimic's strategy of regressing the policy onto gradient-derived action targets~\cite{lu2026nablamimic}; the underlying strategy is that strong FORL algorithms should recycle expensive simulator gradients.

\subsubsection{Truncated Batching}
In SHAC, long BPTT windows improve state coverage, but also result in instability due to exploding gradients. On the other hand, short windows keep gradients stable but can result in overfitting and myopic learning.

To solve this coverage-stability tradeoff, we introduce \textit{truncated batching} in BatchSHAC. Instead of using a single BPTT chain per actor update, we cut the computational chain of long rollouts into $K$ short windows. Each window is bootstrapped by the critic and treated as a batch-parallel rollout, resulting in a backward pass with $K \times N$ batches, where $N$ is the number of parallel environments (Alg.~\ref{alg:recipe}).
Because every window now ends in a critic bootstrap, the policy gradient is $K$ times more sensitive to poor value estimates, which motivates the architectural components of Sec.~\ref{sec:architectural} to stabilize training.

\subsection{Architectural Components}
\label{sec:architectural}

\subsubsection{Twin Categorical Critics}
To prevent value overestimation and improve the stability of value regression, FlashSAC~\cite{KimD-RSS-26} uses twin categorical critics. This stability matters under truncated batching, where each of the $K$ windows ending in a critic bootstrap multiplies the policy gradient's sensitivity to critic error. We incorporate twin critics and categorical parameterization into DashFORL's critic networks as a means to stabilize training.

\subsubsection{Weight Projection}

SimbaV2~\cite{lee2025hyperspherical} and FlashSAC~\cite{KimD-RSS-26} project their networks' weights onto fixed-norm spheres after every optimizer step. This keeps the scale of activations and gradients from drifting over training, which can prove especially valuable for simulator gradients that are backpropagated through the policy such as in FORL. We incorporate these projected weights in DashFORL's networks and BatchSHAC's gradient updates to constrain and manage learning directions.

\subsubsection{Inverted Residual Blocks}
The actor and critics in DashFORL use the inverted residual block architecture \cite{KimD-RSS-26}, with observation normalization replacing the first BatchNorm and projected LayerNorms replacing the hidden projected BatchNorms. Their identity skip paths keep each block's Jacobian near the identity, limiting the compounding amplification of recurrent backpropagation through the policy.

\section{Results}
\label{sec:ppo}

\textbf{Experimental setup:}
We evaluate each method in identical environments with a 10-iteration contact solver cap. Training returns are computed from stochastic policy evaluations (1024 episodes per point), and wall-clock time excludes said evaluation time. All training and evaluation are run on an RTX-5080 GPU. We compare BatchSHAC (2048 environments, 10M steps) against SHAC (64 environments, 10M steps) and PPO (MJP's tuned settings) on G1 Joystick and LEAP Cube Rotate Z. All algorithms use the same simulator-side components of DashFORL, which largely leaves the forward simulation unchanged.

\begin{figure}[t]
  \centering
  \includegraphics[width=\columnwidth]{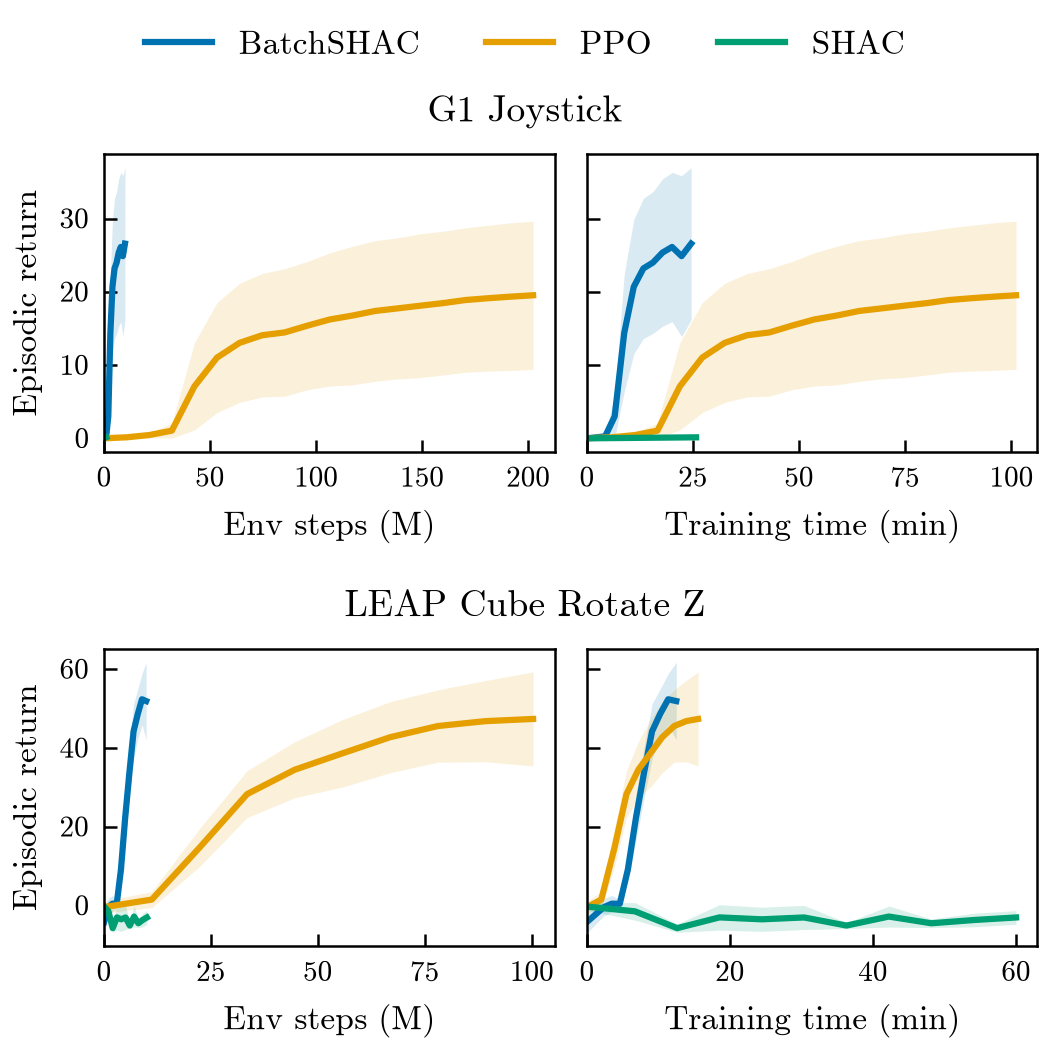}%
  \caption{Episodic return of BatchSHAC, PPO and SHAC on the G1 Joystick (top) and LEAP Cube Rotate Z (bottom) tasks, against environment steps (left) and training wall-clock time on one GPU (right). BatchSHAC exceeds PPO's final return with 10--20$\times$ fewer steps; SHAC learns neither. Lines show the mean over 3 seeds, shaded regions indicate one standard deviation.}
  \label{fig:results}
  \vspace{-10pt}
\end{figure}

\textbf{Results:}
On G1 (Fig.~\ref{fig:results}, top), BatchSHAC reaches a return of $\approx$27 within 10M steps and $\approx$25\,min, above PPO's final $\approx$20 after 200M steps and $\approx$100\,min. On the LEAP Hand, BatchSHAC reaches $\approx$52 within 10M steps against PPO's $\approx$47 after 100M; PPO leads for the first $\sim$9\,min, and both finish within $\sim$16\,min. SHAC learns neither task.

\textbf{Analysis:}
SHAC is unstable, likely because MJP's PPO-tailored rewards are naively smoothed with SoftJAX drop-ins~\cite{pmlr-v306-paulus26a}. DashFORL/BatchSHAC's manipulation hyperparameters are largely untuned: on LEAP Cube Rotate Z, changing the solver's constraint cost smoothing improved the return by up to 1.7$\times$, indicating significant room for improvement via hyperparameter tuning. There, $\sim$80\,\% of BatchSHAC's training time is spent in the differentiable simulator (two thirds of it in the backward pass) and $\sim$15\,\% in network updates. This indicates that our preliminary improvements can synergize with faster simulation kernels, e.g. \cite{mjwarp2025, lu2026nablamimic}.

\section{Discussion and limitations}
\label{sec:discussion}

The collision experiment measures amplification inside the collision routine during passive impacts and deliberately oversamples near-degenerate orientations (Sec.~\ref{sec:collision-stopgrad}). How often the eligible geometry pairs collide during policy rollouts, and how the stop-gradients affect learning, remain to be measured.
The solver analysis concerns MuJoCo's strongly convex optimization; for other contact solvers, the trend between gradient sensitivity and additional iterations is not as strong.

The preliminary results leave two questions open, matching the two hypotheses of Sec.~\ref{sec:intro}: whether DashFORL trains faster than existing methods across tasks, and whether each of its components contributes. Future work will test both on the Go1, G1, Spot, and LEAP Hand tasks with 5 seeds per setting and task-dependent GPU-hour budgets. The metrics are wall-clock time and environment steps to a return $R^\star$, fixed in advance at 90\,\% of the best PPO variant's final return.

In the benchmark, the first hypothesis holds on a task if DashFORL reaches $R^\star$ in less time and fewer steps than PPO~\cite{ZakkaK-RSS-25,rudin2022learning}; FlashSAC~\cite{KimD-RSS-26}, SHAC~\cite{xu2022accelerate}, and SAPO~\cite{xing2024stabilizing} will serve as additional off-policy and first-order baselines. If the first hypothesis fails, we will still characterize the improvements of our framework relative to the FORL baselines.

The second hypothesis will be tested via extensive ablations, where each component listed in Sec.~\ref{sec:intro} is removed from the full framework one at a time. The hypothesis holds if every component removal lowers the return reached within the compute budget or delays reaching $R^\star$. If the second hypothesis fails, we will identify the mechanism behind the unexpected gain in performance. Furthermore, this may lead to insights about underlying learning mechanisms and provide guidance for future FORL frameworks.

\bibliographystyle{plainnat}
\bibliography{refs}

@inproceedings{xu2022accelerate,
  title     = {\href{https://openreview.net/forum?id=ZSKRQMvttc}{Accelerated Policy Learning with Parallel Differentiable Simulation}},
  author    = {Xu, Jie and Makoviychuk, Viktor and Narang, Yashraj and Ramos, Fabio and others},
  full_author    = {Xu, Jie and Makoviychuk, Viktor and Narang, Yashraj and Ramos, Fabio and Matusik, Wojciech and Garg, Animesh and Macklin, Miles},
  booktitle = {International Conference on Learning Representations},
  year      = {2022},
  _url       = {https://openreview.net/forum?id=ZSKRQMvttc}
}

@inproceedings{xing2024stabilizing,
  title     = {\href{https://openreview.net/forum?id=DRiLWb8bJg}{Stabilizing Reinforcement Learning in Differentiable Multiphysics Simulation}},
  author    = {Xing, Eliot and Luk, Vernon and Oh, Jean},
  booktitle = {International Conference on Learning Representations},
  _editor    = {Y. Yue and A. Garg and N. Peng and F. Sha and R. Yu},
  pages     = {91165--91198},
  year      = {2025},
  _url       = {https://openreview.net/forum?id=DRiLWb8bJg}
}

@InProceedings{pmlr-v306-zhong26r,
  title     = {\href{https://proceedings.mlr.press/v306/zhong26r.html}{Reparameterization Proximal Policy Optimization}},
  author    = {Zhong, Hai and Wang, Xun and Li, Zhuoran and Huang, Longbo},
  booktitle = {International Conference on Machine Learning},
  _pages     = {164616--164635},
  year      = {2026},
  _editor    = {Zhang, Tong and Dudik, Miroslav and Jaggi, Martin and Agarwal, Alekh and Li, Sharon and Schuurmans, Dale and Zhu, Jerry and Berkenkamp, Felix and Dong, Hanze and Bietti, Alberto},
  _volume    = {306},
  _series    = {Proceedings of Machine Learning Research},
  _month     = {06--11 Jul},
  _publisher = {PMLR},
  pdf       = {https://raw.githubusercontent.com/mlresearch/v306/main/assets/zhong26r/zhong26r.pdf},
  _url       = {https://proceedings.mlr.press/v306/zhong26r.html}
}

@inproceedings{Paulusetal26diffmjx,
  title     = {\href{https://openreview.net/forum?id=2EGtfFwxx8}{Differentiable Simulation of Hard Contacts with Soft Gradients for Learning and Control}},
  author    = {Paulus, Anselm and Geist, Andreas and Schumacher, Pierre and Musil, V\'{\i}t and others},
  full_author    = {Paulus, Anselm and Geist, Andreas Ren\'{e} and Schumacher, Pierre and Musil, V\'{\i}t and Rappenecker, Simon and Martius, Georg},
  booktitle = {International Conference on Learning Representations},
  _editor    = {C. Vondrick and B. Hariharan and C. Raffel and L. Pinto and D. Yang and A. Faust},
  _pages     = {40599--40626},
  year      = {2026},
  _url       = {https://openreview.net/forum?id=2EGtfFwxx8}
}

@InProceedings{pmlr-v306-paulus26a,
  title     = {\href{https://proceedings.mlr.press/v306/paulus26a.html}{{S}oft{JAX} \& {S}oft{T}orch: Empowering Automatic Differentiation Libraries with Informative Gradients}},
  author    = {Paulus, Anselm and Geist, Andreas Ren\'{e} and Musil, V\'{\i}t and Hoffmann, Sebastian and Martius, Georg},
  booktitle = {International Conference on Machine Learning},
  _pages     = {97506--97540},
  year      = {2026},
  _editor    = {Zhang, Tong and Dudik, Miroslav and Jaggi, Martin and Agarwal, Alekh and Li, Sharon and Schuurmans, Dale and Zhu, Jerry and Berkenkamp, Felix and Dong, Hanze and Bietti, Alberto},
  volume    = {306},
  _series    = {Proceedings of Machine Learning Research},
  _month     = {06--11 Jul},
  publisher = {PMLR},
  pdf       = {https://raw.githubusercontent.com/mlresearch/v306/main/assets/paulus26a/paulus26a.pdf},
  _url       = {https://proceedings.mlr.press/v306/paulus26a.html}
}

@INPROCEEDINGS{KimD-RSS-26,
  AUTHOR    = {Donghu Kim AND Youngdo Lee AND Minho Park AND Kinam Kim AND others},
  FULL_AUTHOR    = {Donghu Kim AND Youngdo Lee AND Minho Park AND Kinam Kim AND Takuma Seno AND I. Made Aswin Nahrendra AND Sehee Min AND Daniel Palenicek AND Florian Vogt AND Danica Kragic AND Jan Peters AND Jaegul Choo AND Hojoon Lee},
  TITLE     = {\href{https://doi.org/10.15607/RSS.2026.XXII.099}{FlashSAC: Fast and Stable Off-Policy Reinforcement Learning for High-Dimensional Robot Control}},
  BOOKTITLE = {Robotics: Science and Systems},
  YEAR      = {2026},
  _ADDRESS   = {Sydney, Australia},
  MONTH     = {July},
  _DOI       = {10.15607/RSS.2026.XXII.099}
}

@INPROCEEDINGS{ZakkaK-RSS-25,
  AUTHOR    = {Kevin Zakka AND Baruch Tabanpour AND Qiayuan Liao AND Mustafa Haiderbhai AND others},
  FULL_AUTHOR    = {Kevin Zakka AND Baruch Tabanpour AND Qiayuan Liao AND Mustafa Haiderbhai AND Samuel Holt AND Jing Yuan Luo AND Arthur Allshire AND Erik Frey AND Koushil Sreenath AND Lueder Alexander Kahrs AND Carmelo Sferrazza AND Yuval Tassa AND Pieter Abbeel},
  TITLE     = {\href{https://doi.org/10.15607/RSS.2025.XXI.020}{Demonstrating MuJoCo Playground}},
  BOOKTITLE = {Robotics: Science and Systems},
  YEAR      = {2025},
  _ADDRESS   = {Los Angeles, CA, USA},
  MONTH     = {June},
  _DOI       = {10.15607/RSS.2025.XXI.020}
}

@inproceedings{kucera2026ostrich,
  title         = {\href{https://arxiv.org/abs/2609.08800}{Ostrich: Taking Large Strides Through Stiff Contact in Differentiable Dynamics}},
  author        = {Ale{\v{s}} Ku{\v{c}}era and Karel Zimmermann},
  year          = {2026},
  eprint        = {2609.08800},
  booktitle     = {arXiv:2609.08800 [cs.RO]},
  archivePrefix = {arXiv},
  primaryClass  = {cs.RO},
  _url           = {https://arxiv.org/abs/2609.08800}
}

@inproceedings{layeghi2026amortisingtrajectoryoptimisationresidual,
  title         = {\href{https://arxiv.org/abs/2607.24959}{Amortising Trajectory Optimisation for Residual {MPC} via Implicit Contact Differentiation}},
  author        = {Daniel Layeghi and Thomas Corb{\`e}res and Calum Arnott and Aditya Kamireddypalli and others},
  full_author        = {Daniel Layeghi and Thomas Corb{\`e}res and Calum Arnott and Aditya Kamireddypalli and Hashim Al-Obaidi and Steve Tonneau and Michael Mistry},
  year          = {2026},
  eprint        = {2607.24959},
  booktitle     = {arXiv:2607.24959 [cs.RO]},
  archivePrefix = {arXiv},
  primaryClass  = {cs.RO},
  _url           = {https://arxiv.org/abs/2607.24959}
}

@inproceedings{lu2026nablamimic,
  title         = {\href{https://arxiv.org/abs/2610.41654}{$\nabla$Mimic: Ultra-Efficient Humanoid Control with Differentiable Simulation}},
  author        = {Lu, Weyl and Chen, Yubei},
  year          = {2026},
  eprint        = {2610.41654},
  booktitle     = {arXiv:2610.41654 [cs.RO]},
  archivePrefix = {arXiv},
  primaryClass  = {cs.RO},
  _url           = {https://arxiv.org/abs/2610.41654}
}

@inproceedings{kim2026diffcontactdifferentiablecontactdynamics,
  title         = {\href{https://arxiv.org/abs/2610.35852}{DiffContact: Differentiable Contact Dynamics for Policy Learning and Contact-Implicit Trajectory Optimization}},
  author        = {Gijeong Kim and Seungbin Oh and Dongyun Kang and Hae-Won Park},
  year          = {2026},
  eprint        = {2610.35852},
  booktitle     = {arXiv:2610.35852 [cs.RO]},
  archivePrefix = {arXiv},
  primaryClass  = {cs.RO},
  _url           = {https://arxiv.org/abs/2610.35852}
}

@inproceedings{blondel2022efficient,
  title     = {\href{https://doi.org/10.52202/068431-0378}{Efficient and Modular Implicit Differentiation}},
  author    = {Blondel, Mathieu and Berthet, Quentin and Cuturi, Marco and Frostig, Roy and others},
  full_author    = {Blondel, Mathieu and Berthet, Quentin and Cuturi, Marco and Frostig, Roy and Hoyer, Stephan and Llinares-L{\'o}pez, Felipe and Pedregosa, Fabian and Vert, Jean-Philippe},
  booktitle = {Advances in Neural Information Processing Systems},
  volume    = {35},
  pages     = {5230--5242},
  _publisher = {Curran Associates, Inc.},
  year      = {2022},
  _doi       = {10.52202/068431-0378}
}

@inproceedings{suh2022differentiable,
  title     = {\href{https://proceedings.mlr.press/v162/suh22b.html}{Do Differentiable Simulators Give Better Policy Gradients?}},
  author    = {Suh, Hyung Ju and Simchowitz, Max and Zhang, Kaiqing and Tedrake, Russ},
  booktitle = {International Conference on Machine Learning},
  _series    = {Proceedings of Machine Learning Research},
  volume    = {162},
  _pages     = {20668--20696},
  publisher = {PMLR},
  year      = {2022}
}

@inproceedings{bellemare2017distributional,
  title     = {\href{https://proceedings.mlr.press/v70/bellemare17a/bellemare17a.pdf}{A Distributional Perspective on Reinforcement Learning}},
  author    = {Bellemare, Marc G. and Dabney, Will and Munos, R{\'e}mi},
  booktitle = {International Conference on Machine Learning},
  _series    = {Proceedings of Machine Learning Research},
  volume    = {70},
  pages     = {449--458},
  publisher = {PMLR},
  year      = {2017}
}

@inproceedings{rudin2022learning,
  title     = {\href{https://proceedings.mlr.press/v164/rudin22a.html}{Learning to Walk in Minutes Using Massively Parallel Deep Reinforcement Learning}},
  author    = {Rudin, Nikita and Hoeller, David and Reist, Philipp and Hutter, Marco},
  booktitle = {Conference on Robot Learning},
  _series    = {Proceedings of Machine Learning Research},
  volume    = {164},
  _pages     = {91--100},
  publisher = {PMLR},
  year      = {2022}
}

@article{schulman2017proximal,
  title         = {\href{https://arxiv.org/abs/1707.06347}{Proximal Policy Optimization Algorithms}},
  author        = {Schulman, John and Wolski, Filip and Dhariwal, Prafulla and Radford, Alec and Klimov, Oleg},
  journal       = {arXiv preprint arXiv:1707.06347},
  year          = {2017},
  eprint        = {1707.06347},
  archivePrefix = {arXiv}
}

@InProceedings{lee2025hyperspherical,
  title = {\href{https://proceedings.mlr.press/v267/lee25u.html}{Hyperspherical Normalization for Scalable Deep Reinforcement Learning}},
  author = {Lee, Hojoon and Lee, Youngdo and Seno, Takuma and Kim, Donghu and Stone, Peter and Choo, Jaegul},
  booktitle = {International Conference on Machine Learning},
  _pages = {33352--33403}, 
  year = {2025}, 
  _volume = {267},
  _series = {Proceedings of Machine Learning Research}, 
  _publisher = {PMLR},
  _url = {https://proceedings.mlr.press/v267/lee25u.html}
}

@inproceedings{supermimic2026,
  title         = {\href{https://arxiv.org/abs/2610.28480}{{SuperMimic}: Scaling Humanoid Whole-Body Control with One Differentiable World Model}},
  author        = {Liao, Qiayuan and Shao, Yiyang and Long, Junfeng and Zakka, Kevin and others},
  full_author        = {Liao, Qiayuan and Shao, Yiyang and Long, Junfeng and Zakka, Kevin and Horowitz, Roberto and Abbeel, Pieter and Sreenath, Koushil},
  year          = {2026},
  eprint        = {2610.28480},
  archivePrefix = {arXiv},
  primaryClass  = {cs.RO},
  booktitle          = {Conference on Robot Learning}
}

@inproceedings{shu2026samephysics,
  title         = {\href{https://arxiv.org/abs/2611.12162v1}{Same Physics, Different Gradients: A State-of-the-Art Report on Differentiable Physics Simulation}},
  author        = {Shu, Lei and Huang, Zizhou and Chen, Yunuo and Li, Yifei and others},
  full_author        = {Shu, Lei and Huang, Zizhou and Chen, Yunuo and Li, Yifei and Du, Tao and Li, Minchen and Stuyck, Tuur and Macklin, Miles and Wu, Kui and Zhu, Bo and Yang, Yin and Lin, Ming C. and Longhini, Alberta and Antonova, Rika and Guibas, Leonidas and Wetzstein, Gordon and Bohg, Jeannette and Jiang, Chenfanfu},
  year          = {2026},
  eprint        = {2611.12162},
  archivePrefix = {arXiv},
  primaryClass  = {cs.GR},
  booktitle     = {arXiv:2611.12162 [cs.GR]}
}

@inproceedings{opat2026opendiffloco,
  title         = {\href{https://arxiv.org/abs/2608.02069}{{Open-DiffLoco}: Open-Source Differentiable Learning for Deployable Blind Quadruped Locomotion}},
  author        = {Opat, Martin},
  year          = {2026},
  eprint        = {2608.02069},
  archivePrefix = {arXiv},
  primaryClass  = {cs.RO},
  booktitle     = {arXiv:2608.02069 [cs.RO]}
}

@misc{mujocodocs,
  author       = {{Google DeepMind}},
  title        = {\href{https://mujoco.readthedocs.io/}{{MuJoCo} Documentation, Version 4.1.0}},
  _howpublished = {Chapters ``Simulation'', ``Modeling'' and ``{MuJoCo} {XLA} ({MJX})''},
  year         = {2026}
}

@misc{mjwarp2025,
  author       = {{Google DeepMind} and {NVIDIA}},
  title        = {\href{https://github.com/google-deepmind/mujoco_warp}{{MuJoCo} {Warp} ({MJWarp})}},
  _howpublished = {\url{https://github.com/google-deepmind/mujoco_warp}},
  year         = {2025}
}

@phdthesis{honein2024dynamics,
  author = {Honein, Theresa Elie},
  title  = {On the Dynamics of Constrained Rigid Bodies},
  school = {University of California, Berkeley},
  year   = {2024},
  url    = {https://escholarship.org/uc/item/24q4h7bc}
}

\end{document}